\documentclass[10pt,twocolumn,letterpaper]{article}

\usepackage[pagenumbers]{cvpr}

\usepackage{microtype}

\usepackage{amsmath,amssymb,algorithm,algpseudocode}
\usepackage{caption}
\usepackage{booktabs,multirow}
\usepackage{colortbl}

\definecolor{cvprblue}{rgb}{0.21,0.49,0.74}
\usepackage[pagebackref,breaklinks,colorlinks,allcolors=cvprblue]{hyperref}

\title{MELT: Multimodal Efficient Layer Trimming without Labels}

\author{Alireza Parsay \quad Parsa Madinei \quad Miguel Eckstein \quad Ramtin Pedarsani\\
University of California, Santa Barbara
}
\begin{document}

\maketitle

\begin{abstract}
Multimodal models keep improving, largely by growing in size. This growth
puts them out of reach wherever a model has to run on local hardware, as it
often must in medicine for reasons of privacy. We present MELT, a method that
trims the decoder of a large multimodal model without ground-truth responses.
MELT scores a layer by skipping it and measuring how far the hidden states of
all later layers drift from those of the original model. Layers are removed
by a greedy algorithm, with the scores computed again after every removal. The
trimmed model is then repaired in two stages by low-rank adapters placed only
around the removed layers, first on hidden states and then on the output
distribution of the original model. The same recipe, with the same hyperparameters, applies to
vision-language, audio-language and audio-vision-language models. Across 27
benchmarks, the trimmed models retain 84\% to 90\% of the original
performance with 25\% of the layers removed, and MELT obtains the highest
overall performance among the compared layer-selection methods on all three
model families. The recovery trains 0.5\% of the weights and takes less than
one hour on a single GPU for Qwen3-VL-8B.
\end{abstract}
\section{Introduction}
\label{sec:intro}
Language models, and the multimodal models built on them, have improved quickly, largely by growing in size, from
about a hundred million parameters in BERT \cite{bert} to hundreds of
billions today \cite{llama3, deepseekv3}. Such models are served from data
centers, yet some applications cannot rely on a remote server. In medicine,
patient data often may not leave the institution, and robot control cannot
wait for a network round trip. One option is to design a more efficient model and train it from scratch \cite{tuba}, but this is computationally expensive. The practical alternative is to trim a model that has already been trained.

Pruning offers two ways to do so. Unstructured methods remove individual
weights \cite{obd, han2015}, which rarely speeds up inference without
specialized hardware. Structured methods remove whole units, such as entire
decoder layers \cite{shortgpt, sleb}, and leave a smaller dense model that is
faster on any device.

Removing decoder layers raises two questions: which layers to remove, and how
to repair the model afterwards. Existing selection rules judge a layer either
by how little it changes its own input \cite{shortgpt, sbi} or by the output
of the model against a reference text \cite{sleb, moslem}. For the repair,
methods either skip it or fine-tune large parts of the model on labeled data
\cite{interlace, huang2026structural}, and most are built around one
modality. What is missing is a label-free selection rule and a cheap repair
that carry over from one modality to the next.

We propose MELT, short for Multimodal Efficient Layer Trimming. MELT answers
the first question with a score that follows a removal through the rest of
the decoder. A candidate layer is skipped, and the score measures how far the
hidden states of all later layers drift from those of the original model. The
output layer is left out of the score, and the scores are computed again
after every removal.

MELT answers the second question with a targeted repair. Low-rank adapters
\cite{lora} are placed only on the layers next to the removed ones and are
trained in two stages, both with the original model as the teacher
\cite{distillation}. The first stage restores the hidden state right after
each gap, and the second matches the output distribution of the original
model. Neither the selection nor the repair requires ground-truth responses.
MELT needs inputs, namely images or audio clips paired with questions, and
the answers that the original model generates for them. Distillation also
aims to preserve the output behavior of a model whose training data and
training stages are not public, where fine-tuning on a new labeled set may
overwrite what it has learned.

Our contributions are the following.
\begin{itemize}
  \item \textbf{A greedy label-free selection score} that aggregates the drift of
  all later layers below the output layer and is recomputed after every removal.
  Giving the output layer a share of the score costs 3.7 points at a pruning
  ratio of 25\% and 8.0 points at 35\%, and skipping the rescoring costs 8.6
  points.
  \item \textbf{A targeted two-stage recovery} with adapters around the gaps.
  It trains about 0.5\% of the weights, takes less than one hour on a single
  GPU for Qwen3-VL-8B, and performs on par with full fine-tuning of the same
  layers.
  \item \textbf{One recipe for three families of models.} With the same
  hyperparameters and 25\% of the layers removed, MELT retains 84\% to 90\%
  of the original performance across 27 benchmarks, and it obtains the
  highest overall performance among the compared layer-selection methods on
  all three models.
\end{itemize}

\section{Related Work}
\begin{figure*}
  \centering
  \includegraphics[width=\textwidth]{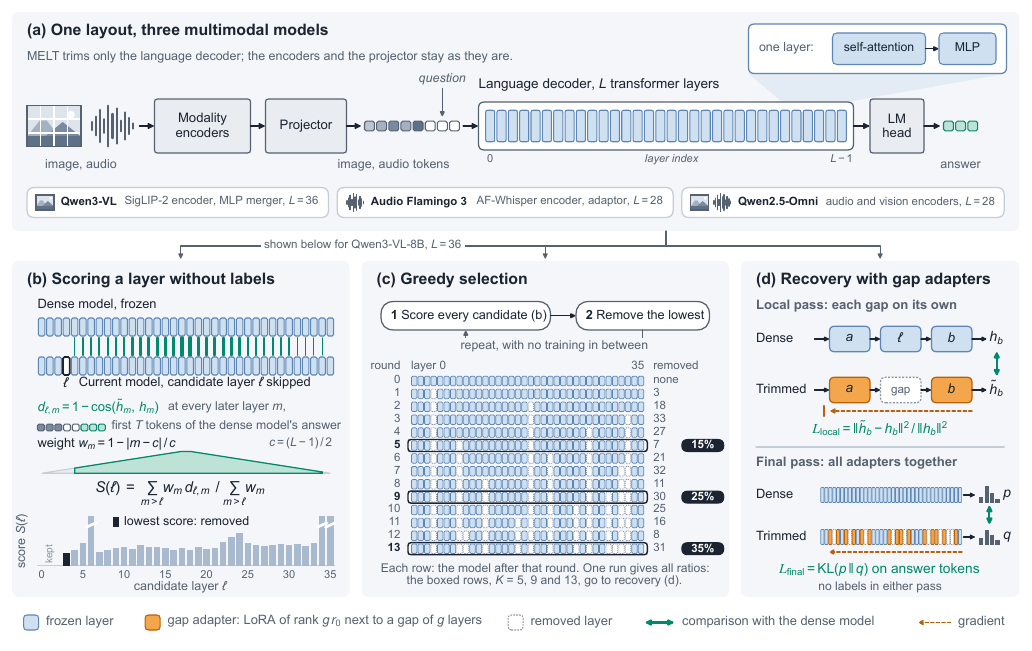}
  \caption{Overview of MELT. \textbf{(a)} The layout shared by the
  vision-language, audio-language and audio-vision-language models. MELT
  trims only the language decoder. The lower panels show the method on Qwen3-VL-8B. \textbf{(b)}
  Each candidate layer is skipped in turn. Its score is the weighted average
  of the distances between the hidden states of the later layers and those of
  the dense model. \textbf{(c)} The layer with the lowest score is removed and
  the scoring is repeated.
  \textbf{(d)} Gap adapters on the layers next to each gap are trained in two
  passes. The local pass restores the hidden state after each gap, and the
  final pass matches the output distribution of the dense model.}
  \label{fig: methodoverview}
\end{figure*}
Model compression follows three main routes. Quantization, coding and
low-rank factorization compress the stored weights
\cite{deepcompression, gptq, awq, pgsvd} and can be combined with pruning. Unstructured pruning removes individual weights that
have little effect on the output \cite{sparsegpt, wanda}. It reduces the
number of parameters, but zeros scattered across a weight matrix do not
change its shape, so the speed gain requires sparse formats or specialized
hardware. Structured pruning removes entire components, which must contribute
little to accuracy and whose removal must reduce inference time on the target
hardware.

Structured methods differ in what they remove. Some reduce the width of every
layer \cite{llmpruner, slicegpt, modegpt}. Minitron \cite{minitron} prunes
both depth and width and retrains with distillation, which requires a share
of the original training data.

Other methods remove entire decoder layers. ShortGPT \cite{shortgpt} scores
each layer by its Block Influence, the change between the hidden states that
enter and leave it. SLEB \cite{sleb} removes one block at a time, the one
whose removal degrades the pruned model least on a small calibration set.
Gromov et al. \cite{gromov} remove a contiguous block chosen by the
similarity of the representations across it and recover with a small amount
of fine-tuning. These methods were designed for text-only language models,
and they lose substantial accuracy on vision-language models
\cite{interlace}.

INTERLACE \cite{interlace} targets vision-language models. It scores
triplets of consecutive layers by the similarity of the hidden states around
them, removes one layer of each selected triplet and fine-tunes another. The
fine-tuning uses about 240 thousand labeled samples and takes several hours
per model. For audio-language models, Iterative Layer Pruning~\cite{moslem} removes layers
iteratively according to translation quality, which requires reference
translations. It then recovers the model with full fine-tuning followed by
quantized low-rank adaptation, both with distillation from the unpruned model.
 Speech Block Influence \cite{sbi} extends ShortGPT to speech
language models.

Closest to our recovery is the study of Huang et
al.~\cite{huang2026structural}, who prune the language backbone of
vision-language models in depth, based on Block
Influence~\cite{shortgpt}, and in width. They recover it with supervised
fine-tuning and with distillation of logits and hidden states. Their work
establishes distillation as an effective recovery for pruned vision-language
models. MELT differs on both sides. It proposes a greedy selection score that
works for vision-language, audio-language and audio-vision-language models,
and it recovers the model without labels in two resource-efficient stages
that train only adapters on the layers around the gaps.

MELT differs from this body of work in three ways. Its selection score is
label-free and follows a removal through all later layers, where earlier
scores look at the candidate layer alone or at the output of the model. Its
recovery is targeted. Low-rank adapters~\cite{lora} sit only on the layers
around each gap, with a rank proportional to the size of the gap. They are
trained first on a representation target and then on the output distribution
of the original model. And the same procedure, with the same hyperparameters,
applies to vision-language, audio-language and audio-vision-language models.

\section{Method}
\begin{algorithm}[t]
\caption{MELT: layer selection and recovery}
\label{alg:melt}
\begin{algorithmic}[1]
\Require decoder layers $0,\dots,L-1$, calibration set $\mathcal{D}$, candidate layers $\mathcal{C}$, number of layers to remove $K$
\Ensure trimmed model
\State generate the answer of the dense model for every $x\in\mathcal{D}$
\State $\mathcal{R}\gets\emptyset$
\For{$k=1,\dots,K$} \Comment{selection, one layer per stage}
    \ForAll{$\ell\in\mathcal{C}\setminus\mathcal{R}$}
        \State compute $S(\ell)$ with Eq.~\eqref{eq:score}
    \EndFor
    \State $\ell_k\gets\arg\min_{\ell\in\mathcal{C}\setminus\mathcal{R}} S(\ell)$
    \State $\mathcal{R}\gets\mathcal{R}\cup\{\ell_k\}$
\EndFor
\State remove the layers in $\mathcal{R}$ and add gap adapters \Comment{recovery}
\State train the adapters of each gap with $\mathcal{L}_{\mathrm{local}}$, Eq.~\eqref{eq:local}
\State train all adapters together with $\mathcal{L}_{\mathrm{final}}$, Eq.~\eqref{eq:final}
\State fold the adapters into the weights
\State \Return the trimmed model
\end{algorithmic}
\end{algorithm}
MELT removes whole layers from the language decoder of a multimodal model and
leaves the rest of the model untouched. The models we study share one layout.
Encoders turn the image or the audio into tokens, a small projector maps them
into the embedding space of the language model, and a transformer decoder
reads them together with the text and writes the answer. The decoder has 36
layers in Qwen3-VL~\cite{qwen3vl} and 28 in Audio Flamingo~3~\cite{af3} and
Qwen2.5-Omni~\cite{qwen25omni}. It holds most of the parameters, so this is
where trimming saves the most.

MELT works in two steps, shown in Fig.~\ref{fig: methodoverview}. It first
chooses the layers to remove, one at a time, and then recovers the lost
accuracy with small adapters placed around the removed layers. Neither step
needs ground-truth responses. Both steps need inputs, in our case images
or audio clips paired with a question, and the answers that the original
model, which we call the dense model, generates for them.

\subsection{Scoring a layer without labels}

Earlier methods score a layer in one of two places. Some look at the layer
itself and take a layer that barely changes its input to be redundant
\cite{shortgpt, sbi}. This view does not see what the later layers do with
the change. Others remove the layer and judge the output of the model against
a reference text \cite{sleb, moslem}. This view needs the reference, and it
penalizes an answer that is correct but worded differently.

MELT takes a middle path. It skips a candidate layer and measures how far the
hidden states of all later layers move away from those of the dense model.

Let the dense model have decoder layers $0,\dots,L-1$, and let $\ell$ be a
candidate layer. For an input $x$ from a calibration set $\mathcal{D}$, the
dense model first generates an answer by greedy decoding. This answer is
appended to the input, and the model is run on this sequence twice, once as it
is and once with layer $\ell$ skipped, so that the two runs are compared on
the same tokens. Let
$\mathcal{P}(x)$ be the positions that predict the first $T$ tokens of the
answer. At a position $t$, let $h_m(x,t)$ be the hidden state after layer $m$
in the dense model, and $\tilde{h}_m(x,t)$ the same state with the candidate
layer $\ell$ skipped. The distance at layer $m$ is the
cosine distance, averaged over the answer positions:

\begin{equation}
d_{\ell,m}(x)=\frac{1}{|\mathcal{P}(x)|}\sum_{t\in\mathcal{P}(x)}
\Bigl(1-\cos\bigl(\tilde{h}_m(x,t),\,h_m(x,t)\bigr)\Bigr).
\label{eq:distance}
\end{equation}
The score of layer $\ell$ is a weighted mean of these distances over the
layers that come after $\ell$, averaged over the calibration set:
\begin{equation}
S(\ell)=\frac{1}{|\mathcal{D}|}\sum_{x\in\mathcal{D}}
\frac{\sum_{m>\ell} w_m\,d_{\ell,m}(x)}
     {\sum_{m>\ell} w_m},
\label{eq:score}
\end{equation}

\begin{equation}
w_m=1-\frac{|m-c|}{c},\qquad c=\frac{L-1}{2}.
\label{eq:weight}
\end{equation}

A low score means that the rest of the decoder behaves almost as before, so
the candidate layer can be removed at little cost.

The score rests on two ideas. The first is to take the contribution of
all later layers into account and not to listen at a single place. A score
that looks only at the candidate layer cannot see what the rest of the decoder
does with the change, and a score that looks only at the output sees the
change after it has been turned into a choice of words. The second idea is to
leave the last layer out. The states of the last layers are
tied to the exact choice of the next token. A change there may reflect a
different wording rather than a different answer. The triangular weights
of Eq.~\eqref{eq:weight} are a simple way to follow both ideas. They are
largest in the middle of the decoder and fall to zero at its two ends, so
every later layer contributes except the last one.
Section~\ref{sec:ablation} examines the two ideas separately.

At the very top of the decoder no later layer has a nonzero weight, and
the denominator of Eq.~\eqref{eq:score} is zero. This happens for the last
remaining layer, which we denote by $m^{\ast}$, and for the layer just before
it as long as layer $L-1$ is still in place. For these candidates the score is
the distance at the end of the decoder,
$S(\ell)=\frac{1}{|\mathcal{D}|}\sum_{x\in\mathcal{D}} d_{\ell,m^{\ast}}(x)$.
When the candidate is $m^{\ast}$ itself, $\tilde{h}_{m^{\ast}}$ is the state
that enters it.

We set the number of answer tokens to $T=32$. An answer with fewer than $T$
tokens contributes all of its positions, and every calibration example has the
same weight, whatever the length of its answer. The score is also computationally cheap, since the hidden states up to the
candidate layer are reused and only the layers above it are run again. In summary,
the score measures how much removing a layer changes the hidden states of the
later layers, compared with the dense model.

\subsection{Greedy selection}
MELT removes one layer per round, as listed in Algorithm~\ref{alg:melt}. The
first round scores every candidate in the dense model and removes the layer
with the lowest score. Every later round does the same on the model that is
left, which we call the current model. Let $\mathcal{R}$ be the set of layers
already removed. Eq.~\eqref{eq:score} is then applied with $\tilde{h}_m$ taken
from the current model with the candidate skipped, and with the sums running
only over the later layers that are still in place, $m\notin\mathcal{R}$. The scores are computed again in every round, because the effect of a layer
depends on which other layers are still in place. The comparison is always
with the dense model and never with the model of the previous round. Each
score therefore measures the total drift that the model would show if the
candidate were removed on top of the layers already gone. No training takes
place between rounds.

For a target ratio $\rho$, the selection stops after
$K=\mathrm{round}(\rho L)$ rounds. Some layers can be kept out of the candidate set $\mathcal{C}$. In Qwen3-VL the first three decoder layers also receive visual features directly from the vision encoder, and we never remove them.

\subsection{Recovery with gap adapters}

Removing layers costs performance. We recover it by training a small number of
new weights, while all original weights stay frozen.

We call a run of consecutive removed layers a gap. The layer just before a gap
and the layer just after it now have to make up for what is missing. This is
where we place low-rank adapters, LoRA~\cite{lora}, as shown in
Fig.~\ref{fig: methodoverview}. Every linear projection of these two layers,
in the attention block and in the MLP, gets an adapter. The rank grows with
the gap size. A layer next to a gap with $g$ removed layers gets rank $g\,r_0$, and a
layer that sits between two gaps gets the sum of the two ranks. We use
$r_0=32$.

The adapters are trained in two passes, and both passes take their targets
from the dense model. The local pass uses a representation target, the hidden state of the
dense model right after a gap, and repairs each gap where the damage occurs.
The final pass uses a behavioral target, the output distribution of the dense
model, and adjusts all adapters jointly.

\paragraph{Local pass.}
Each gap is first repaired on its own. Let $a$ and $b$ be the layers before
and after a gap. Their adapters are trained so that the hidden state after
layer $b$ in the trimmed model, $\tilde{h}_b$, matches the one in the dense
model, $h_b$:
\begin{equation}
\mathcal{L}_{\mathrm{local}}=\frac{1}{|\mathcal{V}(x)|}\sum_{t\in\mathcal{V}(x)}
\frac{\lVert\tilde{h}_b(x,t)-h_b(x,t)\rVert^2}{\lVert h_b(x,t)\rVert^2},
\label{eq:local}
\end{equation}
where $\mathcal{V}(x)$ contains all token positions of the sequence. Dividing
by the norm of the target keeps a few positions with very large activations
from dominating the loss. The gradient does not leave the stretch from $a$ to
$b$, so all gaps are trained in parallel and independently of one
another. Two gaps that share a bordering layer are trained as one stretch.
A gap at the end of the decoder has no layer after it. Only the layer
before it then carries adapters, and the target is the hidden state of the
dense model after its last layer. A gap at the start is treated in the same
way, with adapters only on the layer after it.

\paragraph{Final pass.}
All adapters are then trained together, end to end, by knowledge
distillation~\cite{distillation}. The trimmed model is asked to give the same
next-token distribution as the dense model at the answer positions:
\begin{equation}
\mathcal{L}_{\mathrm{final}}=\frac{1}{|\mathcal{P}(x)|}\sum_{t\in\mathcal{P}(x)}
\mathrm{KL}\bigl(p(\cdot\mid x,t)\,\big\Vert\,q(\cdot\mid x,t)\bigr),
\label{eq:final}
\end{equation}
where $p$ and $q$ are the output distributions of the dense and the trimmed
model, and $\mathcal{P}(x)$ now covers the first 64 tokens of the dense
model's answer.

Equations~\eqref{eq:local} and~\eqref{eq:final} are written for one
example $x$. Each pass minimizes the mean of its loss over its own set of
training examples, summed over the gaps in the local pass and estimated on
mini-batches. The two training sets are disjoint from each other and from the
calibration set $\mathcal{D}$ of the selection.

After training, the adapters are folded into the weights of their layers.

The local pass needs only hidden states and the
final pass only output distributions, and both come from the dense model. The trimmed model therefore
learns directly from the dense model and does not need ground-truth responses.

\section{Experiments}
\begin{table*}[t]
\centering
\footnotesize
\setlength{\tabcolsep}{2pt}
\renewcommand{\arraystretch}{1.08}
\caption{\textbf{MELT on three families of multimodal models.} Performance relative to the dense model, in percent, with 15\%, 25\% and 35\% of the decoder layers removed. For the columns marked $^{\ast}$ the metric is word error rate and the ratio is inverted. \emph{Overall} is the mean over the benchmarks of a panel.}
\label{tab:main}

\begin{tabular*}{\textwidth}{@{\extracolsep{\fill}}l*{12}{c}@{}}
\toprule
\multicolumn{13}{@{}l}{\textbf{(a) Vision-language:} Qwen3-VL-8B~\cite{qwen3vl}} \\
\addlinespace[2pt]
 & \multicolumn{3}{c}{Text / Chart} & \multicolumn{3}{c}{General VQA} & \multicolumn{3}{c}{Perception} & \multicolumn{2}{c}{Inst.\ \& Sci.} & \\
\cmidrule(lr){2-4}\cmidrule(lr){5-7}\cmidrule(lr){8-10}\cmidrule(lr){11-12}
Removed & ChartQA & OCRBench & TextVQA & MMBench & POPE & RWQA & HR-4K & HR-8K & V$^{*}$ & MIA & SciQA & Overall \\
\midrule
15\%  & 95.7 & 94.3 & 95.0 & 92.4 & 99.8 & 93.5 & 100.8 & 102.0 & 92.5 & 92.8 & 90.4 & \textbf{95.4} \\
25\%  & 90.7 & 88.2 & 90.0 & 83.7 & 99.4 & 85.1 & 94.4 & 95.7 & 93.1 & 86.9 & 81.7 & \textbf{89.9} \\
35\%  & 85.9 & 87.5 & 86.2 & 75.7 & 97.8 & 83.3 & 85.9 & 85.2 & 78.8 & 73.0 & 71.8 & \textbf{82.8} \\
\midrule
\end{tabular*}

\begin{tabular*}{\textwidth}{@{\extracolsep{\fill}}l*{14}{c}@{}}
\multicolumn{15}{@{}l}{\textbf{(b) Audio-language:} Audio Flamingo~3~\cite{af3}} \\
\addlinespace[2pt]
 & \multicolumn{6}{c}{Understanding and reasoning} & \multicolumn{4}{c}{Sound and music} & \multicolumn{2}{c}{Speech recognition} & Caption & \\
\cmidrule(lr){2-7}\cmidrule(lr){8-11}\cmidrule(lr){12-13}\cmidrule(lr){14-14}
Removed & MMAU & MMAR & MMSU & MMAU-P & AIR-F & AIR-C & MuCho & NS7k & Cl-AQA & M-AVQA & Libri$^{\ast}$ & TED$^{\ast}$ & Clotho & Overall \\
\midrule
15\%  & 97.0 & 86.9 & 92.8 & 91.8 & 95.4 & 96.5 & 96.5 & 99.3 & 101.8 & 95.5 & 85.9 & 96.8 & 91.8 & \textbf{94.4} \\
25\%  & 95.3 & 80.9 & 92.1 & 88.5 & 93.1 & 92.5 & 90.6 & 96.9 & 102.7 & 91.4 & 75.6 & 93.8 & 82.4 & \textbf{90.4} \\
35\%  & 90.5 & 76.9 & 83.5 & 80.3 & 82.9 & 85.0 & 77.8 & 91.1 & 98.8 & 79.5 & 53.0 & 64.9 & 66.6 & \textbf{79.3} \\
\midrule
\end{tabular*}

\begin{tabular*}{\textwidth}{@{\extracolsep{\fill}}l*{13}{c}@{}}
\multicolumn{14}{@{}l}{\textbf{(c) Audio-vision-language:} Qwen2.5-Omni-7B~\cite{qwen25omni}} \\
\addlinespace[2pt]
 & \multicolumn{6}{c}{Image} & \multicolumn{6}{c}{Audio} & \\
\cmidrule(lr){2-7}\cmidrule(lr){8-13}
Removed & ChartQA & TextVQA & MMBench & RWQA & HR-4K & SciQA & MMAU & MMAR & MuCho & NS7k & Libri$^{\ast}$ & Clotho & Overall \\
\midrule
15\%  & 93.5 & 97.0 & 91.4 & 91.4 & 92.9 & 92.4 & 95.1 & 91.0 & 92.0 & 89.3 & 90.9 & 98.0 & \textbf{92.9} \\
25\%  & 87.4 & 94.2 & 84.1 & 83.3 & 79.6 & 82.6 & 92.7 & 83.6 & 84.2 & 81.5 & 91.2 & 61.1 & \textbf{83.8} \\
35\%  & 77.7 & 87.3 & 69.9 & 70.7 & 61.4 & 73.7 & 85.0 & 72.9 & 68.6 & 96.4 & 76.4 & 56.5 & \textbf{74.7} \\
\bottomrule
\end{tabular*}

\vspace{2pt}
{\scriptsize MMAU-P: MMAU-Pro; AIR-F/C: AIR-Bench Foundation/Chat; MuCho: MuChoMusic; NS7k:
NonSpeech7k; Cl-AQA: ClothoAQA; M-AVQA: MUSIC-AVQA; Libri: LibriSpeech; TED: TED-LIUM.}
\end{table*}

\subsection{Experimental setup}

\paragraph{Models and pruning ratios.}
We apply MELT to Qwen3-VL-8B and Qwen3-VL-4B~\cite{qwen3vl},
Qwen2.5-Omni-7B~\cite{qwen25omni} and Audio Flamingo~3~\cite{af3}. For
Qwen2.5-Omni we prune the Thinker, the component that generates text. We
remove 15\%, 25\% and 35\% of the decoder layers, which corresponds to 5, 9
and 13 of the 36 layers of Qwen3-VL, and to 4, 7 and 10 of the 28 layers of
the other two models. A single selection run to 35\% yields the layer sets
for all three ratios.

\paragraph{Datasets.}
For the two vision-language models we use a pool of 62{,}000 image and
question pairs sampled from FineVision~\cite{finevision}, following the
sampling procedure of INTERLACE~\cite{interlace}. For Audio Flamingo~3 we
constructed a pool of 50{,}000 audio clips with questions on sound, music and
speech, described in the supplementary material.
Qwen2.5-Omni uses an equal mix of the two pools. Each pool is divided into
three disjoint parts: 3{,}000 examples for layer selection, a part for
the local pass, and 20{,}000 examples for the final
pass. The local pass takes 3{,}000 examples per removed layer from its
part, and no example appears in two parts. The supplementary material gives
the exact sizes. The answers of the dense model are generated once by greedy
decoding, with at most 64 tokens.

\begin{table*}[t]
\centering
\footnotesize
\setlength{\tabcolsep}{3pt}
\renewcommand{\arraystretch}{1.08}
\caption{\textbf{Comparison at a pruning ratio of 25\%.} Performance relative to the dense model, in percent, by task group. Rows marked \emph{original} apply a method as published, and rows marked \emph{+ MELT recovery} keep its layer selection and use the recovery of MELT. The best result in each column is in bold.}
\label{tab:comparison}
\begin{tabular*}{\textwidth}{@{\extracolsep{\fill}}ll*{8}{c}@{}}
\toprule
 & & \multicolumn{4}{c}{Image tasks} & \multicolumn{3}{c}{Audio tasks} & \\
\cmidrule(lr){3-6}\cmidrule(lr){7-9}
       &          & Text /  & General &            & Inst.\ \& & Underst.\ \& & Sound \& & Transcr.\ \& &         \\
Method & Recovery & Chart   & VQA     & Perception & Sci.      & reason.      & music    & caption      & Overall \\
\midrule
\rowcolor{gray!15}
\multicolumn{10}{c}{\textit{Vision-language: Qwen3-VL-8B}~\cite{qwen3vl}} \\
Iterative Layer Pruning~\cite{moslem} + MELT recovery & adapters    & 89.7 & 89.2 & 81.3 & 87.4 & -- & -- & -- & 86.9 \\
SLEB~\cite{sleb}, original                 & none        & 62.2 & 71.1 & 69.8 & 71.5 & -- & -- & -- & 68.4 \\
SLEB + MELT recovery                       & adapters    & 90.2 & 88.1 & 83.8 & 87.9 & -- & -- & -- & 87.5 \\
INTERLACE~\cite{interlace}, original       & fine-tuning & 88.5 & 85.7 & 74.9 & \textbf{91.0} & -- & -- & -- & 84.5 \\
INTERLACE + MELT recovery                  & adapters    & 89.5 & 90.6 & 84.8 & 87.9 & -- & -- & -- & 88.2 \\
MELT                                       & adapters    & \textbf{90.9} & \textbf{92.0} & \textbf{93.2} & 89.9 & -- & -- & -- & \textbf{91.7} \\
\addlinespace[3pt]
\rowcolor{gray!15}
\multicolumn{10}{c}{\textit{Audio-language: Audio Flamingo~3}~\cite{af3}} \\
Iterative Layer Pruning~\cite{moslem} + MELT recovery & adapters    & -- & -- & -- & -- & \textbf{91.3} & 91.5 & 80.1 & 88.0 \\
Speech Block Influence~\cite{sbi} + MELT recovery     & adapters    & -- & -- & -- & -- & 82.9 & 86.7 & 68.3 & 79.6 \\
SLEB~\cite{sleb}, original                 & none        & -- & -- & -- & -- & 61.7 & 74.1 & 35.5 & 57.5 \\
SLEB + MELT recovery                       & adapters    & -- & -- & -- & -- & 85.6 & 90.9 & 84.4 & 86.9 \\
INTERLACE~\cite{interlace}, original & fine-tuning & -- & -- & -- & -- & 77.9 & 74.8 & 87.7 & 79.9 \\
INTERLACE + MELT recovery                  & adapters    & -- & -- & -- & -- & 85.3 & 87.4 & \textbf{88.6} & 86.9 \\
MELT                                       & adapters    & -- & -- & -- & -- & 90.3 & \textbf{92.9} & 83.9 & \textbf{89.2} \\
\addlinespace[3pt]
\rowcolor{gray!15}
\multicolumn{10}{c}{\textit{Audio-vision-language: Qwen2.5-Omni-7B}~\cite{qwen25omni}} \\
Iterative Layer Pruning~\cite{moslem} + MELT recovery & adapters    & 88.4 & 80.6 & 80.0 & 73.5 & 84.0 & 73.3 & 64.3 & 77.9 \\
SLEB~\cite{sleb}, original                 & none        & 55.9 & 41.7 & 57.6 & 56.6 & 49.1 & 55.8 & 42.9 & 50.4 \\
SLEB + MELT recovery                       & adapters    & 88.4 & 81.3 & 75.3 & 78.5 & 84.4 & \textbf{89.1} & \textbf{78.2} & 83.1 \\
INTERLACE~\cite{interlace}, original       & fine-tuning & 86.2 & 76.6 & 78.6 & 74.7 & 76.9 & 70.5 & 64.8 & 75.3 \\
INTERLACE + MELT recovery                  & adapters    & 87.6 & 80.3 & \textbf{83.0} & 80.1 & 85.8 & 78.8 & 74.8 & 81.5 \\
MELT                                       & adapters    & \textbf{90.8} & \textbf{83.7} & 79.6 & \textbf{82.6} & \textbf{88.1} & 82.9 & 76.2 & \textbf{83.8} \\
\bottomrule
\end{tabular*}
\end{table*}

\paragraph{Recovery.}
The gap adapters use a base rank of $r_0=32$ on all seven linear projections
of a bordering layer. Each pass goes once over its data with AdamW, and
the supplementary material lists the remaining hyperparameters. On four
NVIDIA RTX PRO 6000 GPUs, recovery at 25\% takes 21 minutes for Qwen3-VL-8B
and 26 minutes for each of the other two models.

\paragraph{Baselines.}
We compare MELT with the layer selection of SLEB~\cite{sleb},
INTERLACE~\cite{interlace}, the iterative layer pruning of
Moslem~\cite{moslem} and, for audio, Speech
Block Influence~\cite{sbi}. Each method selects its layers on the same
3{,}000 selection examples, except iterative layer pruning, which uses
100 examples as in the original paper. SLEB and Iterative Layer Pruning require the reference answers of these
examples, which we take from the source datasets. INTERLACE removes at most one layer in three and therefore
cannot reach 35\% on a decoder with 28 layers. For SLEB and INTERLACE we
also report the method as published: SLEB without any tuning, and INTERLACE
with its fine-tuning recipe, taken from its released code, on the same
training examples as the recovery of MELT.

\paragraph{Benchmarks and metrics.}
The vision-language models are evaluated with VLMEvalKit on eleven
benchmarks: ChartQA, OCRBench, TextVQA, MMBench, POPE, RealWorldQA,
HRBench4K, HRBench8K, V$^{*}$, MIA-Bench and ScienceQA. The main results in Table~\ref{tab:main} allow up to 2{,}048 generated
tokens. The comparison with other methods and the ablations use the
short-answer setting of INTERLACE, with 50 tokens. The two settings give
different numbers for the same model, so results should be compared within
one setting. Audio Flamingo~3 is evaluated on thirteen
benchmarks covering understanding and reasoning, sound and music, speech
recognition and captioning, as listed in Table~\ref{tab:main}. Qwen2.5-Omni is
evaluated on six of the image benchmarks and six of the audio benchmarks.
Together with HallusionBench, HalluAudio and CMM, which are used only in
the hallucination study, this gives 27 distinct benchmarks.
We report performance relative to
the dense model, in percent. For word error rate, where lower is better, this
is the error of the dense model divided by the error of the trimmed model.
The supplementary material gives the absolute scores. Every number comes
from a single run.

\subsection{Main results}
Table~\ref{tab:main} reports the performance of MELT relative to the dense
model at three pruning ratios. MELT transfers across all three model families
with the same hyperparameters. At a pruning ratio of 25\%, the trimmed models
retain 89.9\% of the dense performance on Qwen3-VL-8B, 90.4\% on Audio
Flamingo~3 and 83.8\% on Qwen2.5-Omni.
The degradation is not uniform across benchmarks. POPE and ClothoAQA remain
within 3\% of the dense model at every ratio. Speech recognition degrades the
most: at 35\%, the word error rate of Audio Flamingo~3 rises from 1.52 to 2.87
on LibriSpeech and from 3.35 to 5.16 on TED-LIUM. Among the image benchmarks,
the largest drops at 35\% occur on ScienceQA and MIA-Bench. Model size also
matters. Qwen3-VL-4B retains 84.2\% at 25\% and degrades faster than the 8B
model at every ratio, which is consistent with lower redundancy in the smaller
decoder. We also evaluated the trimmed models on hallucination benchmarks for
both modalities. The simpler probes are almost unaffected, and the harder
ones lose about as much as the overall performance, which suggests that
trimming lowers general capability and does not add a specific tendency to
hallucinate. The supplementary material reports these results and the
comparison of the two model sizes.

For Qwen3-VL-8B at 25\%, selecting the nine layers takes
about 1.3 hours and recovery about one hour on a single RTX Pro 6000 GPU,
so the complete preparation takes about 2.3 hours. Selection
requires only forward passes, and recovery trains 43.7M parameters, which is
about 0.5\% of the weights of the model. The selection also does not have to
be repeated for a lower pruning ratio, since its first removals are the layer
set for that ratio and only the recovery is run again. After recovery the
adapters are merged into the weights, so the trimmed model is a standard
model with 25\% fewer decoder layers.

\subsection{Comparison with other methods}

Table~\ref{tab:comparison} compares MELT with various layer-selection methods at
a pruning ratio of 25\%. In the rows marked \emph{+ MELT recovery}, a method
only chooses the layers and the trimmed model is recovered exactly as for
MELT, which isolates the contribution of the selection. In the rows marked
\emph{original}, a method is applied as published. The task groups are those
of Table~\ref{tab:main}, with speech recognition and captioning merged, and
Audio Flamingo~3 is compared on the ten benchmarks on which all methods were
run.

With the same recovery for every selection, MELT obtains the highest overall
performance on all three models: 91.7\% against 88.2\% for INTERLACE on
Qwen3-VL-8B, 89.2\% against 88.0\% for iterative layer pruning on Audio
Flamingo~3, and 83.8\% against 83.1\% for SLEB on Qwen2.5-Omni. The
runner-up is a different method each time, so none of the baselines is
the strongest alternative on all three models. On Qwen3-VL-8B, MELT is best
in three of the four task groups and leads in perception by 8.4 points, while
INTERLACE with its own fine-tuning leads in instruction and science. On Audio
Flamingo~3, MELT leads in sound and music, iterative layer pruning in
understanding and reasoning, and INTERLACE in transcription and captioning.

The rows marked \emph{original} show what the recovery contributes. Without
recovery, the layers chosen by SLEB keep 68.4\%, 57.5\% and 50.4\% of the
dense performance on the three models, against 87.5\%, 86.9\% and 83.1\%
with the gap adapters. The fine-tuning of INTERLACE reaches 84.5\%, 79.9\%
and 75.3\%, against 88.2\%, 86.9\% and 81.5\% for the same layers with the
gap adapters, which train far fewer weights.

MELT also has no limit on the pruning ratio, whereas INTERLACE removes one
layer from every three and cannot go beyond 33\%. The results at 15\% and
35\% for Audio Flamingo~3 and Qwen2.5-Omni are given in the supplementary
material. They follow the same trend, and the advantage of MELT grows with
the pruning ratio. The only setting in which MELT is not first is Audio
Flamingo~3 at 15\%, where iterative layer pruning is ahead by 0.5 points.

\section{Ablation studies}
\label{sec:ablation}

The ablations follow the two parts of MELT. We first study the
selection: the layer weights of the score, and whether the scores need to be
computed again after every removal. We then study the recovery: its two
passes and its adapters. All
ablations use Qwen3-VL-8B in the short-answer setting. The studies of the
score and of the two passes are reported at a pruning ratio of 35\%, where
the differences are larger and easier to read, and the supplementary material
repeats them at 25\%. The other ablations use 25\%.

\subsection{Layer weights in the score}
\begin{table}[t]
\centering
\small
\caption{\textbf{Layer weights in the selection score,} on Qwen3-VL-8B at a pruning ratio of 35\%, with the recovery of MELT. Performance relative to the dense model, in percent. The signs $+$ and $-$ mark whether the last layer is included in the score. The last row is MELT.}
\label{tab:ablation_selection}
\setlength{\tabcolsep}{1.5pt}
\begin{tabular*}{\columnwidth}{@{\extracolsep{\fill}}l*{5}{c}@{}}
\toprule
        & Text / & General &          & Inst.\ \& &         \\
Weights & Chart  & VQA     & Percept. & Sci.      & Overall \\
\midrule
Uniform $+$ last layer    & 84.7 & 79.2 & 73.3 & 70.9 & 77.6 \\
Uniform $-$ last layer    & 87.0 & 87.7 & 85.0 & 81.3 & 85.6 \\
Triangular & 86.9 & 88.2 & 85.6 & 78.2 & 85.3 \\
\bottomrule
\end{tabular*}
\end{table}

MELT weights the later layers so that the score reflects the contribution of
each of them and does not rest on a single place such as the output. This
study asks which property of the weighting matters most.
Table~\ref{tab:ablation_selection} changes one property at a time, with the
same greedy selection and the same recovery in every row.

We start from uniform weights over all later layers, the last one included.
The trimmed model then retains 77.6\% of the dense performance, 7.7 points
below MELT. Leaving the last layer out, with the weights still uniform,
raises this to 85.6\%, a gain of 8.0 points. The gain is largest in
perception, with 11.7 points, and smallest in text and chart understanding,
with 2.3 points. This agrees with the reasoning behind the score: the states
of the last layer follow the exact wording of the answer, and a score that
listens to them removes layers that the model needs for the answer itself.
Once the last layer is left out, the shape of the weights matters less.
Triangular and uniform weights are within 0.3 points of each other overall,
and each is ahead in two of the four task groups. The property that matters
most is therefore the exclusion of the last layer, and the precise shape is
secondary. We do not claim that the triangular shape is optimal, and finding
the best weighting is left for future work. The supplementary material
repeats the study at 25\%, with the same outcome.

\subsection{Greedy and one-shot selection}

MELT computes the scores again after every removal. To measure the value of
this step, we select all nine layers at once, the ones with the lowest scores
in the first round, and recover the model in the same way. The one-shot
selection removes layers 3, 4, 7, 8, 11, 16, 17, 18 and 20, which lie in the
lower and middle part of the decoder and are often adjacent. At a pruning
ratio of 25\% these layers retain 83.1\% of the dense performance, against
91.7\% for the greedy selection. The loss falls on general question
answering, perception, and instruction and science, while text and chart
understanding is almost unchanged. Rescoring after every removal is therefore
an essential part of the selection.

\subsection{The two passes of the recovery}
\begin{table}[t]
\centering
\small
\caption{\textbf{Recovery ablation} on Qwen3-VL-8B at a pruning ratio of 35\%, with the layers chosen by MELT. Performance relative to the dense model, in percent. \emph{Full data} trains the final pass on the examples of both passes.}
\label{tab:ablation_recovery}
\setlength{\tabcolsep}{1.5pt}
\begin{tabular*}{\columnwidth}{@{\extracolsep{\fill}}l*{5}{c}@{}}
\toprule
         & Text / & General &          & Inst.\ \& &         \\
Recovery & Chart  & VQA     & Percept. & Sci.      & Overall \\
\midrule
No recovery           & 15.2 & 22.3 & 3.6  & 13.8 & 13.7 \\
Local pass only       & 67.3 & 85.6 & 81.1 & 65.9 & 75.8 \\
Final pass only       & 83.1 & 85.7 & 80.5 & 76.8 & 82.0 \\
Final pass, full data & 86.0 & 86.7 & 79.0 & 78.0 & 82.8 \\
MELT, both passes     & 86.9 & 88.2 & 85.6 & 78.2 & 85.3 \\
\bottomrule
\end{tabular*}
\end{table}

Table~\ref{tab:ablation_recovery} separates the two passes. Without any
recovery the trimmed model keeps 13.7\% of the dense performance. The local
pass alone, which never sees the output of the model, brings it to 75.8\%,
and the final pass alone to 82.0\%. Both passes together reach 85.3\%. To
match the data budget, we also train the final pass alone on all 59{,}000
examples of both passes. It reaches 82.8\%, still 2.5 points below both
passes. More importantly, the difference in perception is 6.6 points. Both
the local and the final pass therefore have their role in the recovery. At
25\% the final pass with full data retains 92.6\% against 91.7\% for both
passes. The local pass thus pays off at the higher pruning ratio, where more
layers are missing. The supplementary material gives the results per
benchmark.

\subsection{Adapters}
Doubling the base rank from 32 to 64 changes the overall performance by 0.4
points. Full fine-tuning of the
same layers trains 66 times as many parameters, takes 79 minutes on one GPU
where the adapters take 58, and gains 0.5 points. Low-rank adapters around
the gaps are therefore enough, as the supplementary material details.

\section{Inference on consumer hardware}

\begin{figure}[t]
\centering
\includegraphics[width=\columnwidth]{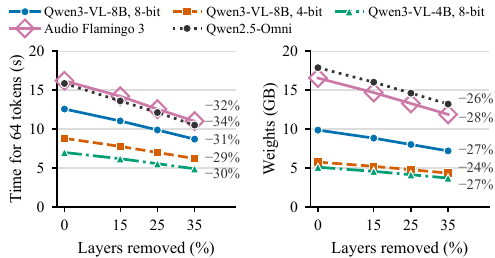}
\caption{\textbf{Inference on a laptop.} Time to generate 64 tokens and size
of the weights in memory on a MacBook Air with an Apple M5 chip. The number
at the end of each line is the saving at a pruning ratio of 35\%.}
\label{fig:laptop}
\end{figure}

Figure~\ref{fig:laptop} reports the models on a MacBook Air with 24\,GB of
memory, with Qwen3-VL in quantized form and the other two models in half
precision. Removing 15\%, 25\% and 35\% of the decoder layers of Qwen3-VL-8B
reduces the time to generate 64 tokens by about 12\%, 21\% and 30\%, and the
size of the weights by 10\%, 19\% and 27\%. Trimming combines with
quantization: the 8B model trimmed by 25\% with 4-bit weights needs 4.8\,GB
and 7.0 seconds, against 9.9\,GB and 12.6 seconds for the dense model with
8-bit weights. Audio Flamingo~3 and Qwen2.5-Omni behave the same way. The
supplementary material reports the decoding speed.

\section{Conclusions}
We presented MELT, which trims the language decoder of a multimodal model
without ground-truth responses. MELT scores a layer by the drift of the later
hidden states when it is skipped, removes layers greedily with rescoring, and
repairs the trimmed model with small adapters around each gap, trained in two
passes against the dense model. The same recipe and hyperparameters apply to
vision-language, audio-language and audio-vision-language models. With a
quarter of the decoder layers removed, the trimmed models retain 84\% to 90\%
of the dense performance, and MELT obtains the highest overall performance
among the compared selection methods on all three models. Selection and
recovery take about 2.3 hours on a single GPU for Qwen3-VL-8B, and the
trimmed model needs about 21\% less time per answer on a laptop. MELT has
limitations. Speech recognition degrades faster than the other tasks at high
pruning ratios, and a smaller decoder leaves less redundancy to remove.
Choosing calibration data that reflects the target tasks, finding the best
weighting of the layers, and extending MELT to the encoders are directions
for future work.

\section{LLM Usage Statement}
In this paper we used Anthropic's Claude in editing the text and in drafting parts of it, and in preparing the figures, tables, and plots. We reviewed, edited and approved all of this material. While we reviewed the literature ourselves, we used Claude for finding and summarizing some of the related papers and for confirming the accuracy of our write-up. We also used the assistance of the Claude agent in developing the scripts and in running the experiments.

\section*{Acknowledgments}
This study was supported by the National Science Foundation (NSF) under
award numbers 2419982, 2342253 and 2236483.

{
\small
\bibliographystyle{ieeenat_fullname}
\bibliography{main}

@inproceedings{bert,
  title     = {{BERT}: Pre-training of Deep Bidirectional Transformers for Language Understanding},
  author    = {Devlin, Jacob and Chang, Ming-Wei and Lee, Kenton and Toutanova, Kristina},
  booktitle = {Proceedings of the 2019 Conference of the North American Chapter of the Association for Computational Linguistics: Human Language Technologies},
  pages     = {4171--4186},
  year      = {2019}
}

@article{llama3,
  title   = {The {Llama} 3 Herd of Models},
  author  = {Grattafiori, Aaron and Dubey, Abhimanyu and Jauhri, Abhinav and others},
  journal = {arXiv preprint arXiv:2407.21783},
  year    = {2024}
}

@article{deepseekv3,
  title   = {{DeepSeek-V3} Technical Report},
  author  = {{DeepSeek-AI}},
  journal = {arXiv preprint arXiv:2412.19437},
  year    = {2024}
}

@inproceedings{obd,
  title     = {Optimal Brain Damage},
  author    = {LeCun, Yann and Denker, John S. and Solla, Sara A.},
  booktitle = {Advances in Neural Information Processing Systems},
  volume    = {2},
  pages     = {598--605},
  year      = {1989}
}

@inproceedings{han2015,
  title     = {Learning both Weights and Connections for Efficient Neural Network},
  author    = {Han, Song and Pool, Jeff and Tran, John and Dally, William J.},
  booktitle = {Advances in Neural Information Processing Systems},
  volume    = {28},
  year      = {2015}
}

@inproceedings{shortgpt,
  title     = {{ShortGPT}: Layers in Large Language Models are More Redundant Than You Expect},
  author    = {Men, Xin and Xu, Mingyu and Zhang, Qingyu and Yuan, Qianhao and Wang, Bingning and Lin, Hongyu and Lu, Yaojie and Han, Xianpei and Chen, Weipeng},
  booktitle = {Findings of the Association for Computational Linguistics: ACL 2025},
  pages     = {20192--20204},
  year      = {2025}
}

@inproceedings{sleb,
  title     = {{SLEB}: Streamlining {LLMs} through Redundancy Verification and Elimination of Transformer Blocks},
  author    = {Song, Jiwon and Oh, Kyungseok and Kim, Taesu and Kim, Hyungjun and Kim, Yulhwa and Kim, Jae-Joon},
  booktitle = {Proceedings of the 41st International Conference on Machine Learning},
  series    = {Proceedings of Machine Learning Research},
  volume    = {235},
  pages     = {46136--46155},
  year      = {2024}
}

@inproceedings{interlace,
  title     = {{INTERLACE}: Interleaved Layer Pruning and Efficient Adaptation in Large Vision-Language Models},
  author    = {Madinei, Parsa and Solgi, Ryan and Wen, Ziqi and Skaza, Jonathan and Eckstein, Miguel and Pedarsani, Ramtin},
  booktitle = {Proceedings of the IEEE/CVF Conference on Computer Vision and Pattern Recognition (CVPR) Findings},
  pages     = {2947--2956},
  year      = {2026}
}

@inproceedings{moslem,
  title     = {Efficient Speech Translation through Model Compression and Knowledge Distillation},
  author    = {Moslem, Yasmin},
  booktitle = {Proceedings of the 22nd International Conference on Spoken Language Translation (IWSLT 2025)},
  pages     = {379--388},
  year      = {2025}
}

@article{sbi,
  title   = {Speech Block Influence: Component-Specific Layer Scoring for Pruning Speech {LLMs}},
  author  = {Yao, Siyu and Huynh, Du Q. and Xu, Lian and Reynolds, Mark},
  journal = {arXiv preprint arXiv:2609.29343},
  year    = {2026}
}

@article{distillation,
  title   = {Distilling the Knowledge in a Neural Network},
  author  = {Hinton, Geoffrey and Vinyals, Oriol and Dean, Jeff},
  journal = {arXiv preprint arXiv:1503.02531},
  year    = {2015}
}

@inproceedings{lora,
  title     = {{LoRA}: Low-Rank Adaptation of Large Language Models},
  author    = {Hu, Edward J. and Shen, Yelong and Wallis, Phillip and Allen-Zhu, Zeyuan and Li, Yuanzhi and Wang, Shean and Wang, Lu and Chen, Weizhu},
  booktitle = {International Conference on Learning Representations},
  year      = {2022}
}

@article{qwen3vl,
  title   = {{Qwen3-VL} Technical Report},
  author  = {Bai, Shuai and Cai, Yuxuan and Chen, Ruizhe and others},
  journal = {arXiv preprint arXiv:2511.21631},
  year    = {2025}
}

@inproceedings{af3,
  title     = {Audio Flamingo 3: Advancing Audio Intelligence with Fully Open Large Audio Language Models},
  author    = {Ghosh, Sreyan and Goel, Arushi and Kim, Jaehyeon and Kumar, Sonal and Kong, Zhifeng and Lee, Sang-gil and Yang, Chao-Han Huck and Duraiswami, Ramani and Manocha, Dinesh and Valle, Rafael and Catanzaro, Bryan},
  booktitle = {Advances in Neural Information Processing Systems},
  volume    = {38},
  year      = {2025}
}

@article{qwen25omni,
  title   = {{Qwen2.5-Omni} Technical Report},
  author  = {Xu, Jin and Guo, Zhifang and He, Jinzheng and Hu, Hangrui and He, Ting and Bai, Shuai and Chen, Keqin and Wang, Jialin and Fan, Yang and Dang, Kai and Zhang, Bin and Wang, Xiong and Chu, Yunfei and Lin, Junyang},
  journal = {arXiv preprint arXiv:2503.20215},
  year    = {2025}
}

@inproceedings{deepcompression,
  title     = {Deep Compression: Compressing Deep Neural Networks with Pruning, Trained Quantization and {Huffman} Coding},
  author    = {Han, Song and Mao, Huizi and Dally, William J.},
  booktitle = {International Conference on Learning Representations},
  year      = {2016}
}

@inproceedings{gptq,
  title     = {{GPTQ}: Accurate Post-Training Quantization for Generative Pre-trained Transformers},
  author    = {Frantar, Elias and Ashkboos, Saleh and Hoefler, Torsten and Alistarh, Dan},
  booktitle = {International Conference on Learning Representations},
  year      = {2023}
}

@inproceedings{awq,
  title     = {{AWQ}: Activation-aware Weight Quantization for {LLM} Compression and Acceleration},
  author    = {Lin, Ji and Tang, Jiaming and Tang, Haotian and Yang, Shang and Chen, Wei-Ming and Wang, Wei-Chen and Xiao, Guangxuan and Dang, Xingyu and Gan, Chuang and Han, Song},
  booktitle = {Proceedings of Machine Learning and Systems},
  year      = {2024}
}

@inproceedings{sparsegpt,
  title     = {{SparseGPT}: Massive Language Models Can Be Accurately Pruned in One-Shot},
  author    = {Frantar, Elias and Alistarh, Dan},
  booktitle = {Proceedings of the 40th International Conference on Machine Learning},
  year      = {2023}
}

@inproceedings{wanda,
  title     = {A Simple and Effective Pruning Approach for Large Language Models},
  author    = {Sun, Mingjie and Liu, Zhuang and Bair, Anna and Kolter, J. Zico},
  booktitle = {International Conference on Learning Representations},
  year      = {2024}
}

@inproceedings{llmpruner,
  title     = {{LLM-Pruner}: On the Structural Pruning of Large Language Models},
  author    = {Ma, Xinyin and Fang, Gongfan and Wang, Xinchao},
  booktitle = {Advances in Neural Information Processing Systems},
  volume    = {36},
  year      = {2023}
}

@inproceedings{slicegpt,
  title     = {{SliceGPT}: Compress Large Language Models by Deleting Rows and Columns},
  author    = {Ashkboos, Saleh and Croci, Maximilian L. and do Nascimento, Marcelo Gennari and Hoefler, Torsten and Hensman, James},
  booktitle = {International Conference on Learning Representations},
  year      = {2024}
}

@inproceedings{modegpt,
  title     = {{MoDeGPT}: Modular Decomposition for Large Language Model Compression},
  author    = {Lin, Chi-Heng and Gao, Shangqian and Smith, James Seale and Patel, Abhishek and Tuli, Shikhar and Shen, Yilin and Jin, Hongxia and Hsu, Yen-Chang},
  booktitle = {International Conference on Learning Representations},
  year      = {2025}
}

@article{minitron,
  title   = {Compact Language Models via Pruning and Knowledge Distillation},
  author  = {Muralidharan, Saurav and Sreenivas, Sharath Turuvekere and Joshi, Raviraj and Chochowski, Marcin and Patwary, Mostofa and Shoeybi, Mohammad and Catanzaro, Bryan and Kautz, Jan and Molchanov, Pavlo},
  journal = {arXiv preprint arXiv:2407.14679},
  year    = {2024}
}

@inproceedings{gromov,
  title     = {The Unreasonable Ineffectiveness of the Deeper Layers},
  author    = {Gromov, Andrey and Tirumala, Kushal and Shapourian, Hassan and Glorioso, Paolo and Roberts, Daniel A.},
  booktitle = {International Conference on Learning Representations},
  year      = {2025}
}

@article{finevision,
  title   = {{FineVision}: Open Data Is All You Need},
  author  = {Wiedmann, Luis and Zohar, Orr and Mahla, Amir and Wang, Xiaohan and Li, Rui and Frere, Thibaud and von Werra, Leandro and Gosthipaty, Aritra Roy and Marafioti, Andr{\'e}s},
  journal = {arXiv preprint arXiv:2510.17269},
  year    = {2025}
}

@article{huang2026structural,
  title   = {Structural Pruning of Large Vision Language Models: A Comprehensive Study on Pruning Dynamics, Recovery, and Data Efficiency},
  author  = {Huang, Yiran and Thede, Lukas and Mancini, Massimiliano and Xu, Wenjia and Akata, Zeynep},
  journal = {International Journal of Computer Vision},
  volume  = {134},
  year    = {2026},
  doi     = {10.1007/s11263-026-02865-5}
}

@article{pgsvd,
  title   = {Activation-Informed {Pareto}-Guided Low-Rank Compression for Efficient {LLM/VLM}},
  author  = {Solgi, Ryan and Madinei, Parsa and Tian, Jiayi and Swaminathan, Rupak and Liu, Jing and Susanj, Nathan and Zhang, Zheng},
  journal = {arXiv preprint arXiv:2510.05544},
  year    = {2025}
}

@article{tuba,
  title   = {{Tucker} Bottleneck Attention for Multi-Dimensional Sequence Modeling},
  author  = {Solgi, Ryan and Madinei, Parsa and Zhang, Zheng},
  journal = {arXiv preprint arXiv:2610.09090},
  year    = {2026}
}
}

\clearpage
\setcounter{page}{1}
\onecolumn
\begin{center}
  {\Large \textbf{MELT: Multimodal Efficient Layer Trimming without Labels}\\[0.5em]
  Supplementary Material}
\end{center}
\vspace{1em}
\appendix

\setcounter{table}{0}
\renewcommand{\thetable}{S\arabic{table}}
\renewcommand{\theHtable}{S\arabic{table}}     
\setcounter{figure}{0}
\renewcommand{\thefigure}{S\arabic{figure}}
\renewcommand{\theHfigure}{S\arabic{figure}}

This supplementary material extends the comparison of the main paper to
other pruning ratios, gives the absolute scores of the dense and the
trimmed models, reports the hallucination benchmarks for all
selection methods, adds the decoding speed of the models on a laptop,
and repeats the ablations of the recovery and of the layer weights at a
pruning ratio of 25\%. It also holds the data and implementation details, the
adapter ablations and the comparison of the two model sizes, which the main
paper only summarizes.

\section{Data and implementation details}

\paragraph{Audio pool.}
The pool for Audio Flamingo~3 holds 50{,}000 audio clips with questions. The
questions on sound and music are drawn from AudioSkills-XL and those on
speech from LongAudio-XL~\cite{af3}, complemented by transcription examples
from VoxPopuli and LibriSpeech. The pool covers three domains, i.e., sound,
music and speech, and four question types, i.e., open-ended, multiple-choice,
yes/no and transcription.

\paragraph{Selection and evaluation.}
The score is computed on the first $T=32$ answer tokens of each of the
3{,}000 selection examples. Prompts follow the native format of each model,
and benchmarks that require a judge use \texttt{gpt-5.4-mini-2026-03-17}.

\paragraph{Split sizes.}
The local pass takes 3{,}000 examples per removed layer from its
part. The image pool holds 39{,}000 examples for this pass, enough for the 13
layers removed at 35\%, which gives 62{,}000 examples in total. The audio pool
holds 27{,}000 of its 50{,}000 clips for this pass. At 35\%, with ten removed
layers, the local pass of Audio Flamingo~3 therefore uses these 27{,}000
clips and not 30{,}000. The mixed pool of Qwen2.5-Omni holds 30{,}000 examples
for the local pass. No example appears in two parts, and neither does an
audio clip.

\paragraph{Sources.}
The audio pool draws on training sources only. LibriSpeech is represented by
utterances of its train-clean-100 part, whereas the benchmark uses
test-clean, and the MusicBench tracks that also appear in MuChoMusic are left
out. The image pool comes from FineVision, a collection of training sets.

\paragraph{Recovery.}
The gap adapters use a base rank of $r_0=32$ and a fixed scale of 2. They are
applied to all seven linear projections of a bordering layer, four in the
attention block and three in the MLP. Both passes make a single pass over
their data with AdamW and no weight decay, a linear warm-up over the first
5\% of the steps followed by cosine decay, and gradient clipping at norm 1.
The learning rate is $2\times10^{-4}$ in the local pass and $1\times10^{-4}$
in the final pass. Each step averages the gradients of four batches, with up
to 6 examples per batch in the local pass and up to 8 in the final pass. The
final pass matches the output probability distribution on the first 64 answer
tokens. On four NVIDIA RTX PRO 6000 GPUs, recovery at 25\% takes 21 minutes
for Qwen3-VL-8B and 26 minutes for each of the other two models.

\section{Comparison at other pruning ratios}
\label{sec:supp_comparison}

The main paper compares the selection methods at a pruning ratio of 25\%.
Tables~\ref{tab:comparison_15} and~\ref{tab:comparison_35} repeat the
comparison at 15\% and 35\% for Audio Flamingo~3 and Qwen2.5-Omni, in the same
setting: every method only selects the layers, and all trimmed models receive
the same recovery. Qwen3-VL-8B is not included, because the other methods
were run on it at 25\% only.

At 15\% the methods are close to each other. On Audio Flamingo~3,
iterative layer pruning~\cite{moslem} obtains the highest overall
performance with 94.3\%, followed by MELT with
93.8\% and SLEB with 93.3\%, and MELT leads in sound and music. On
Qwen2.5-Omni, MELT is first with 92.9\%, ahead of SLEB with 92.3\%.
Iterative layer pruning leads in two of the image groups on this model
but falls to 65.4\% in
transcription and captioning, which lowers its overall performance to
88.7\%.

\begin{table}[!ht]
\centering
\footnotesize
\setlength{\tabcolsep}{3pt}
\renewcommand{\arraystretch}{1.08}
\caption{\textbf{Comparison of layer-selection methods at a pruning ratio of 15\%.} Performance relative to the dense model, in percent, by task group, with the same recovery for all rows. The best result in each column is in bold.}
\label{tab:comparison_15}
\begin{tabular*}{\textwidth}{@{\extracolsep{\fill}}l*{8}{c}@{}}
\toprule
 & \multicolumn{4}{c}{Image tasks} & \multicolumn{3}{c}{Audio tasks} & \\
\cmidrule(lr){2-5}\cmidrule(lr){6-8}
Selection & Text / Chart & General VQA & Perception & Inst.\ \& Sci. & Underst.\ \& reason. & Sound \& music & Transcr.\ \& caption & Overall \\
\midrule
\multicolumn{9}{@{}l}{\textit{Audio-language: Audio Flamingo~3}~\cite{af3}} \\
Iterative Layer Pruning~\cite{moslem} & -- & -- & -- & -- & \textbf{95.1} & 96.7 & 90.9 & \textbf{94.3} \\
Speech Block Influence~\cite{sbi} & -- & -- & -- & -- & 89.2 & 90.9 & 83.9 & 88.1 \\
SLEB~\cite{sleb}                  & -- & -- & -- & -- & 91.5 & 94.0 & \textbf{94.9} & 93.3 \\
INTERLACE~\cite{interlace}        & -- & -- & -- & -- & 92.0 & 94.6 & 90.6 & 92.4 \\
MELT                              & -- & -- & -- & -- & 93.0 & \textbf{97.1} & 91.5 & 93.8 \\
\addlinespace[3pt]
\multicolumn{9}{@{}l}{\textit{Audio-vision-language: Qwen2.5-Omni-7B}~\cite{qwen25omni}} \\
Iterative Layer Pruning~\cite{moslem} & 94.4 & \textbf{93.4} & \textbf{96.0} & 89.6 & \textbf{93.5} & \textbf{92.8} & 65.4 & 88.7 \\
SLEB~\cite{sleb}            & \textbf{95.5} & 88.8 & 88.7 & 91.8 & 92.3 & 91.2 & \textbf{95.6} & 92.3 \\
MELT                        & 95.3 & 91.4 & 92.9 & \textbf{92.4} & 93.0 & 90.7 & 94.4 & \textbf{92.9} \\
\bottomrule
\end{tabular*}
\end{table}

\begin{table}[!ht]
\centering
\footnotesize
\setlength{\tabcolsep}{3pt}
\renewcommand{\arraystretch}{1.08}
\caption{\textbf{Comparison of layer-selection methods at a pruning ratio of 35\%.} Performance relative to the dense model, in percent, by task group, with the same recovery for all rows. INTERLACE~\cite{interlace} cannot reach this ratio on 28 layers. The best result in each column is in bold.}
\label{tab:comparison_35}
\begin{tabular*}{\textwidth}{@{\extracolsep{\fill}}l*{8}{c}@{}}
\toprule
 & \multicolumn{4}{c}{Image tasks} & \multicolumn{3}{c}{Audio tasks} & \\
\cmidrule(lr){2-5}\cmidrule(lr){6-8}
Selection & Text / Chart & General VQA & Perception & Inst.\ \& Sci. & Underst.\ \& reason. & Sound \& music & Transcr.\ \& caption & Overall \\
\midrule
\multicolumn{9}{@{}l}{\textit{Audio-language: Audio Flamingo~3}~\cite{af3}} \\
Iterative Layer Pruning~\cite{moslem} & -- & -- & -- & -- & 77.5 & 79.0 & 66.0 & 74.5 \\
Speech Block Influence~\cite{sbi} & -- & -- & -- & -- & 71.1 & 73.2 & 59.1 & 68.1 \\
SLEB~\cite{sleb}                  & -- & -- & -- & -- & 72.4 & 79.7 & \textbf{69.9} & 73.8 \\
MELT                              & -- & -- & -- & -- & \textbf{83.5} & \textbf{82.8} & 61.5 & \textbf{76.7} \\
\addlinespace[3pt]
\multicolumn{9}{@{}l}{\textit{Audio-vision-language: Qwen2.5-Omni-7B}~\cite{qwen25omni}} \\
Iterative Layer Pruning~\cite{moslem} & 81.9 & \textbf{73.4} & \textbf{72.9} & 67.1 & 74.5 & 67.6 & 55.6 & 70.5 \\
SLEB~\cite{sleb}            & 80.2 & 66.7 & 63.0 & 65.8 & 65.7 & 69.7 & \textbf{74.3} & 70.2 \\
MELT                        & \textbf{82.5} & 70.3 & 61.4 & \textbf{73.7} & \textbf{79.0} & \textbf{82.5} & 66.4 & \textbf{74.7} \\
\bottomrule
\end{tabular*}
\end{table}
At 35\% the differences are larger, and MELT is first on both models. It
leads by 2.2 points on Audio Flamingo~3 and by 4.2 points on Qwen2.5-Omni. The
gain is largest in understanding and reasoning, where MELT retains 83.5\%
against 77.5\% for the next method on Audio Flamingo~3. Transcription and
captioning is the exception: SLEB is ahead of MELT in this group on both
models. INTERLACE has no entry at 35\%, since it removes one layer from every
three and cannot reach this ratio on a decoder with 28 layers.

\section{Absolute scores}
The main paper reports performance relative to the dense model.
Table~\ref{tab:absolute_groups} gives the absolute scores behind these
numbers, so that the practical effect of trimming can be judged directly. The
group columns are means of accuracies, with the F1 score for POPE, the
OCRBench score divided by ten, and the MIA-Bench score. Lower is better for
word error rate.
\begin{table*}[!ht]
\centering
\small
\caption{\textbf{Absolute scores} of the dense models and of MELT, by task group. Accuracies in percent; word error rate and CIDEr have their own columns. A dash marks a column that does not apply.}
\label{tab:absolute_groups}
\setlength{\tabcolsep}{5pt}
\resizebox{\ifdim\width>\linewidth\linewidth\else\width\fi}{!}{%
\begin{tabular}{@{}l*{9}{c}@{}}
\toprule
 & Text / & General & & Inst.\ \& & Underst.\ \& & Sound \& & Libri & TED & Clotho \\
 & Chart & VQA & Perception & Sci. & reason. & music & WER~$\downarrow$ & WER~$\downarrow$ & CIDEr \\
\midrule
\multicolumn{10}{@{}l}{\textit{Qwen3-VL-8B~\cite{qwen3vl}}} \\
Dense & 85.8 & 81.7 & 76.8 & 83.3 & -- & -- & -- & -- & -- \\
MELT, 15\% & 81.4 & 78.0 & 75.3 & 76.1 & -- & -- & -- & -- & -- \\
MELT, 25\% & 76.8 & 73.4 & 72.4 & 69.9 & -- & -- & -- & -- & -- \\
MELT, 35\% & 74.2 & 70.2 & 63.8 & 60.2 & -- & -- & -- & -- & -- \\
\midrule
\multicolumn{10}{@{}l}{\textit{Qwen3-VL-4B~\cite{qwen3vl}}} \\
Dense & 83.9 & 81.3 & 77.3 & 81.6 & -- & -- & -- & -- & -- \\
MELT, 15\% & 80.4 & 77.3 & 73.0 & 73.4 & -- & -- & -- & -- & -- \\
MELT, 25\% & 74.9 & 71.9 & 62.3 & 61.7 & -- & -- & -- & -- & -- \\
MELT, 35\% & 69.3 & 66.2 & 56.0 & 52.4 & -- & -- & -- & -- & -- \\
\midrule
\multicolumn{10}{@{}l}{\textit{Audio Flamingo 3~\cite{af3}}} \\
Dense & -- & -- & -- & -- & 66.7 & 73.4 & 1.52 & 3.35 & 0.483 \\
MELT, 15\% & -- & -- & -- & -- & 62.3 & 71.4 & 1.77 & 3.46 & 0.443 \\
MELT, 25\% & -- & -- & -- & -- & 60.6 & 68.6 & 2.01 & 3.57 & 0.398 \\
MELT, 35\% & -- & -- & -- & -- & 56.0 & 61.6 & 2.87 & 5.16 & 0.321 \\
\midrule
\multicolumn{10}{@{}l}{\textit{Qwen2.5-Omni~\cite{qwen25omni}}} \\
Dense & 84.4 & 76.1 & 74.2 & 88.0 & 69.5 & 63.4 & 2.49 & -- & 0.190 \\
MELT, 15\% & 80.4 & 69.5 & 69.0 & 81.3 & 64.8 & 57.3 & 2.74 & -- & 0.186 \\
MELT, 25\% & 76.7 & 63.7 & 59.1 & 72.7 & 61.5 & 52.4 & 2.73 & -- & 0.116 \\
MELT, 35\% & 69.6 & 53.5 & 45.6 & 64.9 & 55.2 & 54.0 & 3.26 & -- & 0.107 \\
\bottomrule
\end{tabular}%
}
\end{table*}

\section{Hallucination benchmarks under MELT}
Removing layers could make a model more prone to describing content that is
not in the input, so we evaluate the trimmed models on hallucination
benchmarks for both modalities. Table~\ref{tab:hallucination} shows that the
simpler probes are almost unaffected. On POPE, the accuracy of Qwen3-VL-8B
drops by only 1.7 points at 35\%. On CMM, the accuracy of Audio Flamingo~3
stays within one point of the dense model at 35\% and is higher at 15\% and
25\%. The harder benchmarks lose more. HallusionBench falls from 73.8\% to
65.7\% on Qwen3-VL-8B and HalluAudio from 67.1\% to 57.9\% on Audio
Flamingo~3 at 35\%. These losses are comparable to the overall loss in
Table~\ref{tab:main}, which suggests that trimming lowers general capability
and does not add a specific tendency to hallucinate. The supplementary
material reports the same benchmarks for the other selection methods.

\begin{table}[t]
\centering
\footnotesize
\setlength{\tabcolsep}{3pt}
\caption{\textbf{Hallucination benchmarks under MELT.} Absolute scores in percent. \emph{Acc} and \emph{F1} are measured on POPE, and \emph{HallB} is HallusionBench.}
\label{tab:hallucination}
\begin{tabular*}{\columnwidth}{@{\extracolsep{\fill}}lccccc@{}}
\toprule
 & \multicolumn{3}{c}{Qwen3-VL-8B} & \multicolumn{2}{c}{Audio Flamingo~3} \\
\cmidrule(lr){2-4}\cmidrule(lr){5-6}
Removed & Acc & F1 & HallB & HalluAudio & CMM \\
\midrule
Dense & 88.6 & 88.1 & 73.8 & 67.1 & 86.0 \\
15\%  & 88.4 & 87.9 & 69.2 & 62.4 & 87.0 \\
25\%  & 88.1 & 87.5 & 66.5 & 60.8 & 88.5 \\
35\%  & 86.9 & 86.2 & 65.7 & 57.9 & 85.3 \\
\bottomrule
\end{tabular*}
\end{table}

\section{Hallucination results for all selection methods}
\label{sec:supp_hallucination}

Table~\ref{tab:hallucination_all} reports the hallucination benchmarks of the
main paper for all selection methods, again with the same recovery for every
method. On Audio Flamingo~3 the dense model scores 67.1 on HalluAudio and 86.0 on CMM.
On POPE, in the short-answer setting, the dense Qwen3-VL-8B scores 88.7 in
accuracy and 88.2 in F1, and Speech Block Influence was not run on this
model. On HalluAudio, no method is best at every ratio. Iterative layer
pruning leads at
15\% and 25\% and SLEB at 35\%, and MELT is third at all three ratios, within
1.5 points of the best method at 35\%. On CMM, MELT is the most stable method.
Its accuracy stays within one point of the dense model up to 35\%, whereas
the other methods lose between 9.7 and 32.2 points at that ratio. On POPE,
all methods are within 0.7 points of each other and within 1.3 points of the
dense model, so this benchmark does not separate them.

\begin{table}[!ht]
\centering
\footnotesize
\setlength{\tabcolsep}{3pt}
\renewcommand{\arraystretch}{1.08}
\caption{\textbf{Hallucination benchmarks for all selection methods.} Absolute scores in percent, with the same recovery for every method. POPE uses the short-answer setting. The best result in each column is in bold.}
\label{tab:hallucination_all}
\begin{tabular*}{\textwidth}{@{\extracolsep{\fill}}l*{8}{c}@{}}
\toprule
 & \multicolumn{6}{c}{Audio Flamingo~3} & \multicolumn{2}{c}{Qwen3-VL-8B} \\
\cmidrule(lr){2-7}\cmidrule(lr){8-9}
 & \multicolumn{2}{c}{15\%} & \multicolumn{2}{c}{25\%} & \multicolumn{2}{c}{35\%} & \multicolumn{2}{c}{25\%} \\
\cmidrule(lr){2-3}\cmidrule(lr){4-5}\cmidrule(lr){6-7}\cmidrule(lr){8-9}
Selection & HalluAudio & CMM & HalluAudio & CMM & HalluAudio & CMM & POPE Acc & POPE F1 \\
\midrule
Iterative Layer Pruning~\cite{moslem} & \textbf{66.1} & \textbf{88.0} & \textbf{66.8} & \textbf{88.5} & 56.1 & 76.3 & 87.5 & 86.8 \\
Speech Block Influence~\cite{sbi} & 61.8 & 84.3 & 58.2 & 83.0 & 58.4 & 53.8 & -- & -- \\
SLEB~\cite{sleb}                  & 64.2 & 82.3 & 62.4 & 84.5 & \textbf{59.4} & 71.5 & 87.4 & 87.3 \\
INTERLACE~\cite{interlace}        & 54.6 & 85.5 & 55.3 & 79.8 & -- & -- & \textbf{88.1} & \textbf{87.8} \\
MELT                              & 62.4 & 87.0 & 60.8 & \textbf{88.5} & 57.9 & \textbf{85.3} & 87.8 & 87.2 \\
\bottomrule
\end{tabular*}
\end{table}

\section{Decoding speed on a laptop}
\label{sec:laptop_speed}

\begin{figure}[!ht]
\centering
\includegraphics[width=0.67\textwidth]{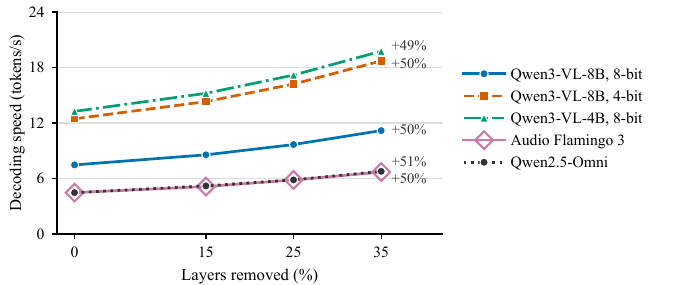}
\caption{\textbf{Decoding speed on a laptop}, the same MacBook Air as in the
main paper. Qwen3-VL runs with quantized weights, Audio Flamingo 3 and
Qwen2.5-Omni in half precision. The number at the end of each line is the
gain at a pruning ratio of 35\% over the dense model.}
\label{fig:laptop_speed}
\end{figure}

Figure~\ref{fig:laptop_speed} adds the decoding speed to the laptop
measurements of the main paper. Each run generates 64 tokens for one input,
and we report means over eight inputs. At a pruning ratio of 35\%, all five
models decode about 50\% faster than their dense versions. Qwen3-VL-8B with
8-bit weights rises from 7.5 to 11.2 tokens per second, and Audio Flamingo 3
and Qwen2.5-Omni, which have no quantized build and run in half precision,
rise from 4.5 to 6.7 and 6.8 tokens per second. For Qwen3-VL, the saving in
time also holds for answers of 16 to 256 tokens and for smaller images, where
it lies between 19\% and 23\%.

\section{Recovery ablation by benchmark}

Table~\ref{tab:ablation_recovery_35} gives the recovery ablation of the main
paper for each benchmark, at a pruning ratio of 35\%.

\begin{table*}[!ht]
\centering
\small
\caption{\textbf{Recovery ablation} on Qwen3-VL-8B at a pruning ratio of 35\%, with the layers chosen by MELT. Performance relative to the dense model, in percent. \emph{All examples} trains the final pass on the data of both passes.}
\label{tab:ablation_recovery_35}
\setlength{\tabcolsep}{4pt}
\resizebox{\ifdim\width>\linewidth\linewidth\else\width\fi}{!}{%
\begin{tabular}{@{}l*{12}{c}@{}}
\toprule
 & ChartQA & OCRBench & TextVQA & MMBench & POPE & RWQA & HR-4K & HR-8K & V$^{*}$ & MIA & SciQA & Mean \\
\midrule
No recovery & 2.9 & 14.3 & 28.4 & 0.1 & 63.8 & 3.2 & 5.6 & 5.3 & 0.0 & 26.6 & 0.9 & 13.7 \\
Local pass only & 64.9 & 68.6 & 68.3 & 76.1 & 96.2 & 84.6 & 83.5 & 81.9 & 77.8 & 56.7 & 75.0 & 75.8 \\
Final pass only & 82.6 & 84.1 & 82.5 & 77.6 & 98.0 & 81.6 & 85.5 & 79.5 & 76.6 & 71.3 & 82.3 & 82.0 \\
Final pass only, all examples & 84.6 & 88.8 & 84.6 & 76.6 & 99.4 & 84.0 & 80.8 & 83.3 & 72.8 & 72.6 & 83.5 & 82.8 \\
MELT, both passes & 86.0 & 89.3 & 85.5 & 81.4 & 98.1 & 85.1 & 84.0 & 88.7 & 84.2 & 74.5 & 82.0 & 85.3 \\
\bottomrule
\end{tabular}%
}
\end{table*}

Table~\ref{tab:ablation_recovery_25} repeats the recovery ablation of the
main paper at a pruning ratio of 25\%. The order of the variants is the same
as at 35\%, with smaller differences. Without recovery the trimmed model
keeps 72.2\% of the dense performance. The local pass alone gives 85.3\% and
the final pass alone 90.5\%, and both passes together reach 91.7\%. As in the
main paper, the final pass alone is trained either on its own 20{,}000
examples or on all examples of both passes, 47{,}000 at this ratio. With the
budget matched it retains 92.6\%, which is 0.9 points above both passes and
within the run-to-run variation. At
25\% the local pass therefore brings no measurable gain, in contrast to 35\%,
where the two-pass recovery is 2.5 points ahead at the same budget.

\begin{table*}[t]
\centering
\small
\caption{\textbf{Recovery ablation} on Qwen3-VL-8B at a pruning ratio of 25\%. Performance relative to the dense model, in percent. \emph{All examples} trains the final pass on the data of both passes.}
\label{tab:ablation_recovery_25}
\setlength{\tabcolsep}{4pt}
\resizebox{\ifdim\width>\linewidth\linewidth\else\width\fi}{!}{%
\begin{tabular}{@{}l*{12}{c}@{}}
\toprule
 & ChartQA & OCRBench & TextVQA & MMBench & POPE & RWQA & HR-4K & HR-8K & V$^{*}$ & MIA & SciQA & Mean \\
\midrule
No recovery & 59.7 & 65.8 & 67.1 & 60.6 & 97.7 & 74.7 & 80.0 & 79.7 & 66.5 & 71.3 & 71.1 & 72.2 \\
Local pass only & 65.7 & 83.9 & 77.5 & 87.2 & 98.0 & 86.2 & 93.2 & 97.1 & 82.9 & 78.2 & 88.0 & 85.3 \\
Final pass only & 89.1 & 89.0 & 87.3 & 87.0 & 99.2 & 88.5 & 96.5 & 95.1 & 88.0 & 82.3 & 92.9 & 90.5 \\
Final pass only, all examples & 89.7 & 92.1 & 89.3 & 90.3 & 99.5 & 92.8 & 95.0 & 94.9 & 93.0 & 88.5 & 93.3 & 92.6 \\
MELT, both passes & 91.9 & 91.7 & 89.1 & 88.0 & 98.8 & 89.2 & 91.4 & 97.1 & 91.1 & 84.8 & 94.9 & 91.7 \\
\bottomrule
\end{tabular}%
}
\end{table*}
\section{Adapter ablations}
\begin{table}[t]
\centering
\footnotesize
\setlength{\tabcolsep}{2pt}
\caption{\textbf{Adapter ablations on Qwen3-VL-8B} at a pruning ratio of 25\%. Performance relative to the dense model, in percent, on multiple-choice, \emph{MC}, and open-ended, \emph{Open}, benchmarks.}
\label{tab:ablation}
\begin{tabular*}{\columnwidth}{@{\extracolsep{\fill}}lcccc@{}}
\toprule
Variant & Params & MC & Open & Overall \\
\midrule
MELT                                  & 43.7M & 91.7 & 91.3 & 91.5 \\
\addlinespace[2pt]
\multicolumn{5}{@{}l}{\textit{Recovery}} \\
Base rank $r_0=64$                    & 87.3M & 92.3 & 91.5 & 91.9 \\
Full fine-tuning                      & 2.89B & 92.0 & 92.0 & 92.0 \\
\bottomrule
\end{tabular*}
\end{table}
\paragraph{Adapter rank.}

Table~\ref{tab:ablation} reports the adapter ablations on the nine
benchmarks that were evaluated for these variants. Doubling the base rank $r_0$ from 32 to 64 doubles the number of trainable
parameters, listed as \emph{Params} in Table~\ref{tab:ablation}, and raises the overall performance by 0.4 points, which is within
the variation between repeated evaluations. On Audio Flamingo~3, base ranks
of 16, 32 and 64 retain 89.2\%, 90.2\% and 89.9\% of the dense performance.
The rank therefore has little effect, and we use $r_0=32$ in all experiments.

\paragraph{Adapters and full fine-tuning.}

We replace the gap adapters with full fine-tuning of the same layers, the
ones next to each gap, with the same two passes, the same data and no ground-truth responses.
This trains 2.89B parameters, 66 times as many as the adapters, and takes 79
minutes on one GPU where the adapters take 58. The gain is 0.5 points. Low-rank
adapters on the layers around the gaps are therefore enough to recover the
trimmed model.

\section{Model size}
Table~\ref{tab:size} compares Qwen3-VL-8B with Qwen3-VL-4B, which has the
same 36 decoder layers and fewer parameters in each layer. The smaller model
loses more at every ratio, and the gap widens from 1.2 points at 15\% to 6.8
points at 35\%. The difference is concentrated in perception and in
instruction and science benchmarks, while text, chart and general question
answering are affected about equally. This is consistent with lower
redundancy in the smaller decoder.

\begin{table}
\centering
\footnotesize
\setlength{\tabcolsep}{1.2pt}
\caption{\textbf{Effect of model size.} Performance relative to the dense model, in percent, by task group, in the setting of Table~\ref{tab:main}.}
\label{tab:size}
\begin{tabular*}{\columnwidth}{@{\extracolsep{\fill}}llccccc@{}}
\toprule
Model &  & Text / Chart & General VQA & Percept. & Inst.\ \& Sci. & Overall \\
\midrule
8B & 15\% & 95.0 & 95.2 & 98.4 & 91.6 & 95.4 \\
   & 25\% & 89.6 & 89.4 & 94.4 & 84.3 & 89.9 \\
   & 35\% & 86.5 & 85.6 & 83.3 & 72.4 & 82.8 \\
\addlinespace[2pt]
4B & 15\% & 95.8 & 94.9 & 94.5 & 90.4 & 94.2 \\
   & 25\% & 89.2 & 88.3 & 80.7 & 76.0 & 84.2 \\
   & 35\% & 82.5 & 81.0 & 72.5 & 63.8 & 76.0 \\
\bottomrule
\end{tabular*}
\end{table}

\section{Layer-weight ablation at a pruning ratio of 25\%}
\begin{table}[!ht]
\centering
\small
\caption{\textbf{Layer weights in the selection score,} on Qwen3-VL-8B at a pruning ratio of 25\%, with the recovery of MELT. Performance relative to the dense model, in percent, by task group.}
\label{tab:ablation_selection_25}
\setlength{\tabcolsep}{4pt}
\begin{tabular}{@{}l*{5}{c}@{}}
\toprule
 & Text / Chart & General VQA & Perception & Inst.\ \& Sci. & Overall \\
\midrule
Uniform, last layer included & 91.8 & 87.7 & 85.1 & 85.7 & 87.8 \\
Uniform, last layer excluded & 90.6 & 92.3 & 92.8 & 89.7 & 91.5 \\
Triangular, last layer excluded, MELT & 90.9 & 92.0 & 93.2 & 89.9 & 91.7 \\
\bottomrule
\end{tabular}
\end{table}
Table~\ref{tab:ablation_selection_25} repeats the study of the layer
weights at a pruning ratio of 25\%. Uniform weights with the last layer
included retain 87.8\% of the dense performance. Leaving the last layer out
raises this to 91.5\%, and the triangular weights of MELT retain 91.7\%. The
last two select the same nine layers, so their difference of 0.2 points is
run-to-run variation. With the last layer included, uniform weights are ahead
in text and chart understanding by 0.9 points and behind in the other three
groups, by 4.2 to 8.1 points.

\end{document}